\documentclass[letterpaper]{article} %
\usepackage[preprint]{aaai2027}   %
\usepackage[hyphens]{url}  %
\usepackage{graphicx} %
\usepackage{natbib}  %
\usepackage{caption} %
\usepackage{algorithm}
\usepackage{algorithmic}
\usepackage{amsmath,amssymb,amsfonts}
\usepackage{textcomp}
\usepackage{pifont}
\usepackage{colortbl}
\usepackage{bm}
\usepackage[strings]{underscore}
\usepackage{longtable}
\usepackage{chngcntr}
\usepackage{makecell}
\usepackage{booktabs}
\usepackage{multirow}

\newcommand{\graycell}[1]{\cellcolor{gray!20}#1}

\usepackage{newfloat}
\usepackage{listings}
\DeclareCaptionStyle{ruled}{labelfont=normalfont,labelsep=colon,strut=off} %
\floatstyle{ruled}
\newfloat{listing}{tb}{lst}{}
\floatname{listing}{Listing}

\title{HiSAR: Hierarchical Patient State-Action Representations for Efficient EHR World Modeling}
\author{
    Guanglin Zhou\textsuperscript{\rm 1}\corresponding,
    Shaoan Xie\textsuperscript{\rm 2},
    Salman Khan\textsuperscript{\rm 3, \rm 4},
    Sebastiano Barbieri\textsuperscript{\rm 1, \rm 5}\corresponding
}
\affiliations{
    \textsuperscript{\rm 1}The University of Queensland, Australia\hspace{6mm}
    \textsuperscript{\rm 2}Carnegie Mellon University, USA\\
    \textsuperscript{\rm 3}Mohamed bin Zayed University of Artificial Intelligence, UAE\\
    \textsuperscript{\rm 4}Australian National University, Australia\hspace{6mm}
    \textsuperscript{\rm 5}The University of New South Wales, Australia\\
    \{guanglin.zhou, s.barbieri\}@uq.edu.au \hspace{5mm} shaoan@cmu.edu \hspace{5mm} salman.khan@mbzuai.ac.ae
}

\begin{document}

\maketitle

\begin{abstract}
World models are emerging as a direction for electronic health record (EHR) modeling because they naturally align with the dynamic and interventional nature of clinical care, where clinicians infer patient states and anticipate how treatments may shape future trajectories. Despite this promise, developing EHR world models faces a fundamental representation bottleneck. Unlike vision and language domains, which benefit from mature pretrained encoders, EHRs are highly heterogeneous and inherently structured. Existing methods often serialize these records into text and rely on pretrained language models to derive state and action representations, which obscures native EHR structure and makes world-model training highly inefficient. In this paper, we introduce \textbf{HiSAR}, a Hierarchical patient State-Action Representation framework for efficient EHR world modeling. HiSAR is built around three essential inductive biases of EHR trajectories: clinical content, schema semantics, and observation context. It represents clinical observations and interventions at the atomic variable level, organizes them through a clinical hierarchy, and learns action-conditioned transitions between latent patient states. This design shifts EHR world modeling from encoding textified patient descriptions toward efficient learning of native structured state-action dynamics. Experiments on ICU EHR data show that HiSAR improves the efficiency of world-model training while learning stable, clinically meaningful latent trajectories that retain strong utility for downstream clinical tasks. These findings highlight HiSAR's potential as a practical foundation for scalable EHR world modeling.
\end{abstract}

\begin{links}
    \link{Code}{https://github.com/jameszhou-gl/HiSAR}
\end{links}

\section{Introduction}
Electronic health records (EHRs) provide longitudinal records of clinical care, capturing vital signs, laboratory measurements, medications, procedures, diagnoses, and other clinical events over time~\cite{johnson2016mimic, johnson2023mimic}. Existing EHR models have achieved substantial progress in task-specific outcome prediction, such as estimating mortality or readmission risk~\cite{rajkomar2018scalable,harutyunyan2019multitask}, and in autoregressive medical event forecasting for future event prediction or synthetic EHR generation~\cite{theodorou2023synthesize,renc2024zero,zhou2025hisgt,zhou2026coogee}.
\begin{figure}[!t]
\centering
\includegraphics[width=0.99\linewidth,keepaspectratio]{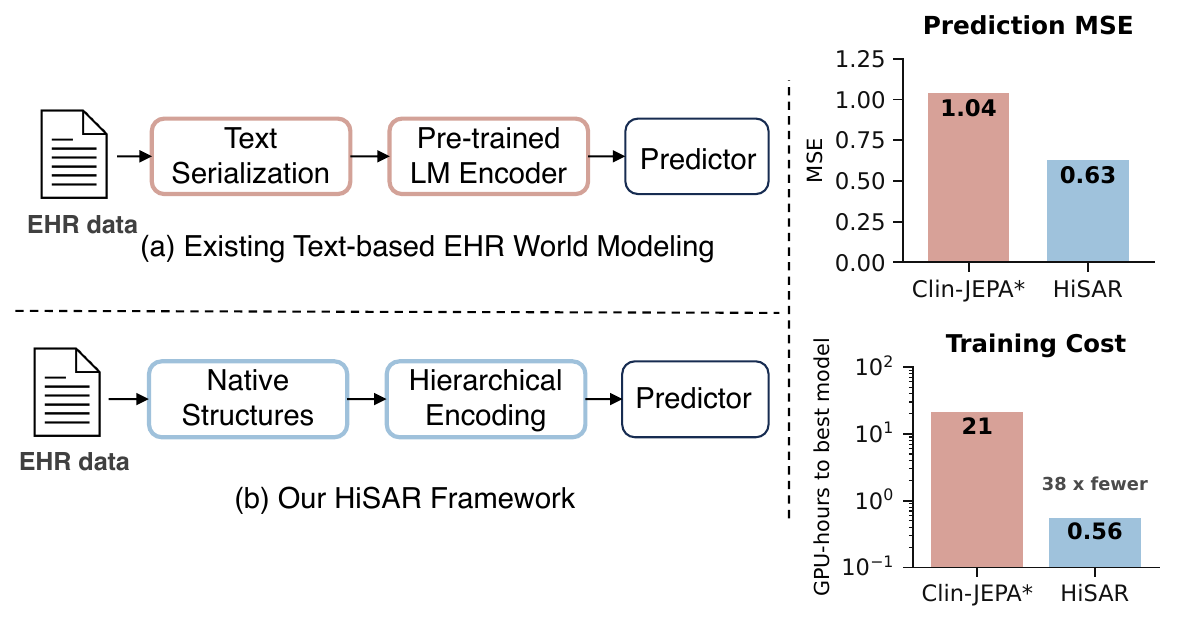}
\caption{
Motivation illustration.
(a) Existing EHR world models serialize structured observations and actions into text and encode them with a pretrained language model.
(b) HiSAR instead preserves native EHR structure through a clinical hierarchy, reducing one-hour observation-space prediction MSE from 1.04 to 0.63 and training time from 21 to 0.56 GPU-hours.
}
\label{fig_motivation}
\end{figure}
However, these paradigms do not fully capture how clinical care unfolds over time. Task-specific models typically compress patient care into a predefined endpoint, such as an outcome at a fixed horizon, rather than modeling the continuous, multi-step evolution of the patient's condition.
Autoregressive sequence models capture temporal dependencies, but often represent physiological observations and medical interventions within a single event stream, effectively treating clinical actions as passive observations. Yet in clinical care, doctors infer a patient's underlying health state from measurements, choose or adjust treatments, and monitor how the patient evolves in response~\cite{croskerry2009universal}. This discrepancy motivates a shift from endpoint prediction or passive event forecasting toward patient-state simulation conditioned on medical interventions.

World models provide a natural formulation for this shift. A world model learns a compact latent state, conditions state transitions on actions, and simulates multi-step future trajectories~\cite{lecun2022path,xing2025critiques,maes2026leworldmodel}. In medicine, this corresponds to representing a patient's current health status and modeling how that status evolves following clinical actions~\cite{feng2026static}. For example, after diagnosing a patient with type 2 diabetes from laboratory measurements such as elevated HbA1c, a clinician may reason about how metformin versus a GLP-1 receptor agonist could lead to different trajectories in glycemic control, weight, or downstream cardiovascular risk~\cite{saeed2026medical}. This form of reasoning is closer to action-conditioned trajectory modeling than to isolated endpoint prediction or passive event forecasting.
However, developing such world models for EHRs introduces a fundamental \emph{representation bottleneck}: unlike vision and language domains, where world models can rely on mature pretrained encoders for pixels or text, EHRs lack an equivalent encoder.

Recent EHR world-model attempts have begun to formulate patient trajectories as sequences of states and actions~\cite{adam2026patient,mu2026ehrworld,yang2026clin}, but the corresponding representations are often obtained by serializing structured EHRs into natural-language text and encoding them with a pretrained language model (LM) encoder (Figure~\ref{fig_motivation}(a)). This strategy is convenient and human-readable, but it shifts the burden of representing clinical structure onto a general-purpose encoder. Native clinical signals, including variable identity, value type, unit, missingness, and measurement frequency, are expressed only implicitly through text. This limitation is amplified in world-model training, where state and action embeddings must be computed repeatedly across many time steps and prediction horizons. Thus, text-based EHR encoding is not merely a suboptimal implementation; it creates a representation bottleneck that limits efficient learning of patient-state dynamics.

To address this bottleneck, we introduce HiSAR, a Hierarchical State-Action Representation framework for EHR world models, as shown in Figure~\ref{fig_motivation}(b). HiSAR encodes each EHR variable using three complementary inductive biases: \emph{clinical content}, the recorded numerical or categorical value; \emph{schema semantics}, the variable's identity, clinical grouping, value type, role, and unit; and \emph{observation context}, its missingness, recency, and measurement frequency. These components are embedded at the variable level and aggregated through a clinical variable-to-concept-to-category hierarchy to produce distinct latent patient states and clinical actions at each time interval. Given a finite history of encoded states, clinical actions, and static admission context, an action-conditioned Transformer predicts the next latent patient state. This follows the joint-embedding predictive view of world modeling~\cite{balestriero2025lejepa}. Experiments on intensive care unit (ICU) trajectories show that HiSAR learns predictable and clinically structured latent dynamics while retaining strong downstream utility.

In summary, our main contributions are:
\begin{itemize}
\item We formulate EHR world modeling as latent state-action transition learning over structured clinical trajectories, and identify text-based state-action encoding as a key bottleneck for scalable and efficient EHR world models.
\item We introduce HiSAR, a hierarchical patient state-action representation framework that directly encodes clinical content, schema semantics, and observation context through a variable-to-concept-to-category hierarchy.
\item We demonstrate on ICU EHR trajectories that HiSAR supports latent transition prediction, clinically meaningful trajectory separation, downstream clinical prediction, and substantially more efficient representations than text-based encoding.
\end{itemize}

\section{Related Work}

\paragraph{EHR Modeling.}
Electronic health record (EHR) modeling aims to transform heterogeneous longitudinal patient data into computational representations for clinical prediction, forecasting, and generation. Existing work has advanced through two prominent paradigms, each capturing only part of the dynamic and interventional structure of clinical care. The first formulates EHR modeling as task-specific risk prediction, where patient histories are encoded to estimate predefined endpoints such as mortality, readmission, length of stay, disease onset, or phenotype labels~\cite{rajkomar2018scalable,harutyunyan2019multitask,yang2023pyhealth}. These models have achieved strong predictive performance, but they are usually optimized for fixed outcomes or horizons rather than for modeling step-by-step patient evolution.
The second formulates EHR modeling as autoregressive medical event simulation, supporting future event prediction, trajectory forecasting, and synthetic EHR generation~\cite{theodorou2023synthesize,renc2024zero,zhou2025hisgt,zhou2026coogee}. These models better capture temporal dependencies, but they often represent diagnoses, physiological observations, medications, and procedures within a homogeneous token sequence. As a result, clinical interventions are modeled as events to be predicted rather than actions that condition subsequent patient-state transitions. Thus, existing EHR paradigms provide strong foundations for endpoint prediction and event forecasting, but they are not primarily designed for learning action-conditioned state dynamics. This limitation motivates recent efforts to formulate EHR trajectories in terms of patient states, clinical actions, and latent transitions, which we discuss next.

\paragraph{Medical World Models.}
World models learn latent representations of system states and predict how those states evolve under actions, enabling multi-step rollout and simulation~\cite{lecun2022path,xing2025critiques}. This formulation is increasingly being explored in medicine, where reasoning about future trajectories under interventions is important to clinical decision-making~\cite{saeed2026medical,feng2026static}. Related causal inference methods estimate treatment effects on predefined outcomes from observational data~\cite{zhou2022cycle,zhou2023meta,Zhou2025-tai-survey}, whereas world models simulate how the full patient state evolves under a sequence of actions.
Existing medical world-model efforts span several settings, including medical imaging~\cite{yang2025medical,munim2026echojepa} and surgical or procedural modeling~\cite{koju2025surgical,he2025surgworld}.
Recent \emph{EHR world-modeling efforts} formulate patient histories as sequences of states and actions, but often encode them by serializing structured EHRs into natural-language descriptions and relying on a pretrained LM encoder~\cite{adam2026patient,mu2026ehrworld,yang2026clin}. While convenient and readable, this serialization leaves native clinical structure implicit in the representation. In contrast, we argue that EHR world models require domain-specific encoders that preserve structured clinical information~\cite{xing2026world}, as general-purpose foundation models can transfer poorly to specialized domains under distribution shift~\cite{zhou2024hcvp,han2024how,zhou2026small}; HiSAR therefore takes this LM-encoder paradigm as the representative approach against which to compare.

\begin{figure*}[!th]
\centering
\includegraphics[width=0.99\linewidth,keepaspectratio]{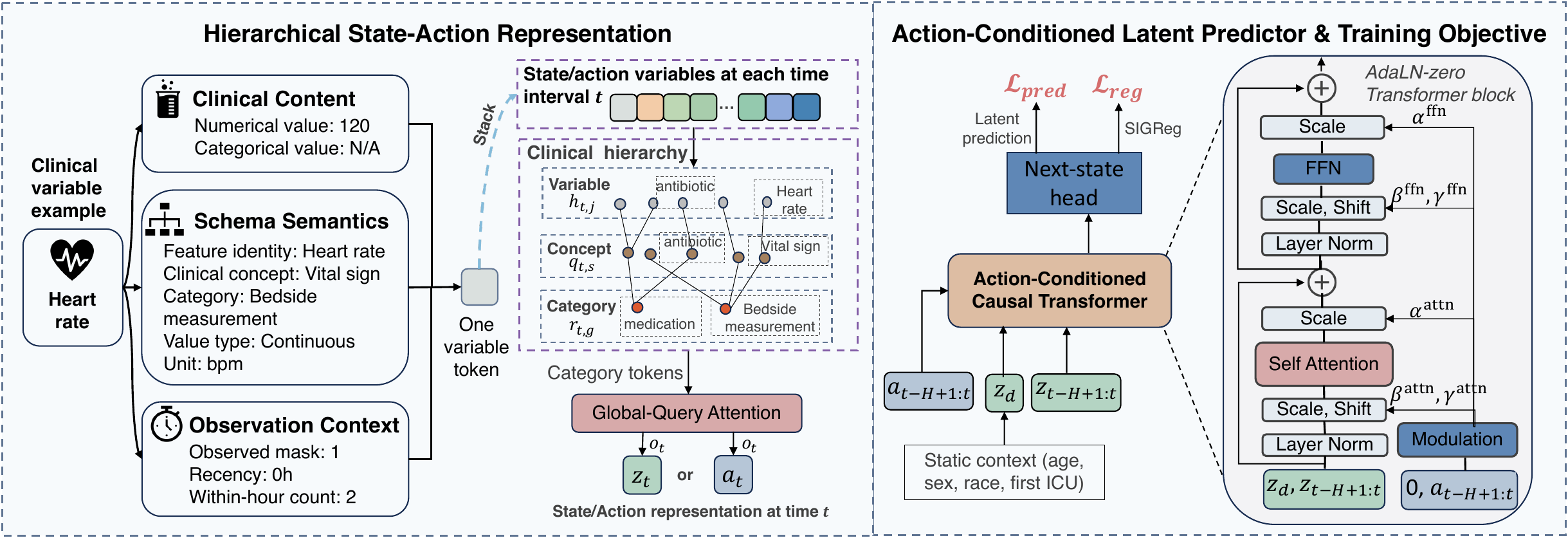}
\caption{
\textbf{Overview of the HiSAR framework.} (Left) HiSAR represents each structured clinical variable by combining recorded content, schema semantics, and observation context, and aggregates variable tokens through a clinical hierarchy to obtain state and action representations for each time interval.
(Right) An action-conditioned causal Transformer predicts the next latent patient state from static demographics, state history, and aligned actions. Actions modulate the Transformer through AdaLN-Zero blocks rather than being appended as sequence tokens.
}
\label{747129059572}
\end{figure*}

\section{Proposed Method}
As shown in Figure~\ref{747129059572}, HiSAR learns a latent world model directly from structured EHR data, avoiding natural-language serialization. It consists of hierarchical state and action encoders that integrate clinical content, schema semantics, and observation context, together with an action-conditioned predictor for latent patient-state transitions.

\subsection{Problem Formulation}
We model ICU trajectories at hourly resolution, preserving frequent physiological and treatment changes while reducing sparsity from irregularly sampled events.
For each patient, let $d$ denote static admission covariates, including age, sex, race, and first-ICU-stay indicator, and let $x_t$ and $u_t$ denote the structured observation and clinical action at hour $t$. Here, $x_t$ includes variables such as vital signs, laboratory measurements, and organ-failure indicators, whereas $u_t$ includes treatments such as medications and renal replacement therapy.
A state encoder $E_s$, an action encoder $E_a$, and a demographic encoder $E_d$ map these inputs into $\mathbb{R}^D$:
\begin{equation}
    z_t=E_s(x_t),\quad a_t=E_a(u_t),\quad z_d=E_d(d).
\end{equation}
Given a finite history of length $H$, HiSAR predicts the next latent patient state as
\begin{equation}
    \hat{z}_{t+1}=P_{\theta}(z_d, z_{t-H+1:t}, a_{t-H+1:t}),
\end{equation}
where \(P_{\theta}\) is the action-conditioned latent predictor.
The target state $z_{t+1}=E_s(x_{t+1})$ is obtained by applying the same state encoder to the structured observations recorded in the next interval. During training, $x_{t+1}$ is used only to construct this target and is not provided as input to the predictor.
The model is trained so that $\hat{z}_{t+1}$ approximates the encoded next state $z_{t+1}$, following the joint-embedding predictive view of world modeling~\cite{maes2026leworldmodel}.

\subsection{Hierarchical State-Action Representation}
To map heterogeneous structured EHR variables into a continuous latent space without relying on a general-purpose language model, HiSAR constructs a dense token for each clinical variable at each time interval. For variable $j$ at time interval $t$, let $x_{t,j}$ denote its recorded value, which may be continuous, categorical, binary, or missing. Let $m_{t,j} \in \{0,1\}$ denote whether the variable is observed in interval $t$, $\delta_{t,j} \in \mathbb{R}$ denote the time since its most recent observation, and $n_{t,j} \in \mathbb{R}$ denote its within-interval measurement count. Let $\rho_j$ denote the static schema metadata for variable $j$, including feature identity, clinical concept, category, value type, role, and unit. HiSAR maps each variable into a dense variable token $h_{t,j} \in \mathbb{R}^{D}$:
\begin{equation}
\label{eq:obs}
    h_{t,j}
    =
    e_{\theta}^{\mathrm{schema}}(\rho_j)
    +
    e_{\theta}^{\mathrm{val}}(v_{t,j}, c_{t,j})
    +
    e_{\theta}^{\mathrm{obs}}(m_{t,j}, \delta_{t,j}, n_{t,j}).
\end{equation}
Specifically, each field in $\rho_j$, including feature identity, clinical concept, category, value type, role, and unit, is mapped through a separate learned embedding table, and the resulting field embeddings are summed to obtain $e_{\theta}^{\mathrm{schema}}(\rho_j) \in \mathbb{R}^D$. The value encoder $e_{\theta}^{\mathrm{val}}$ is type-aware. For a continuous variable with numerical value $v_{t,j}$, the value is projected into the latent dimension by a shared multi-layer perceptron (MLP):
\begin{equation}
    e_{\theta}^{\mathrm{val}}(x_{t,j})
    =
    W_2^{\mathrm{num}}
    \mathrm{GELU}
    \left(
    W_1^{\mathrm{num}} v_{t,j}
    \right),
    \quad
    x_{t,j}=v_{t,j}.
\end{equation}
For a categorical or binary variable with value identifier $c_{t,j}$, the value embedding is obtained from a learned lookup table:
\begin{equation}
    e_{\theta}^{\mathrm{val}}(x_{t,j})
    =
    E^{\mathrm{cat}}(c_{t,j}),
    \quad
    x_{t,j}=c_{t,j}.
\end{equation}
Here, \(W_1^{\mathrm{num}}\) and \(W_2^{\mathrm{num}}\) are learnable parameters of the shared numerical value MLP, and \(E^{\mathrm{cat}}\) is a learnable categorical embedding table.
The observation-context encoder $e_{\theta}^{\mathrm{obs}}$ maps missingness, recency, and measurement frequency into the same latent dimension:
\begin{equation}
    e_{\theta}^{\mathrm{obs}}(m_{t,j},\delta_{t,j},n_{t,j})
    =
    \mathrm{MLP}_{\mathrm{obs}}
    \left(
    [m_{t,j}, \delta_{t,j}, n_{t,j}]
    \right).
\end{equation}
Thus, each variable token combines what the variable is, what value it takes in the current interval, and how that value was observed.
HiSAR then aggregates variable tokens through a schema-derived clinical hierarchy using learned query attention~\cite{lee2019set}, extending prior evidence that clinical hierarchies and semantics improve EHR modeling~\cite{zhou2025hisgt}. Let $\mathcal{S}$ denote the set of clinical concepts and $\mathcal{G}$ the set of high-level clinical categories. For concept $s \in \mathcal{S}$, let $\mathcal{V}(s)$ be the set of variables assigned to $s$; for category $g \in \mathcal{G}$, let $\mathcal{S}(g)$ be the set of concepts assigned to $g$. For example, $\mathcal{V}(\textit{vital sign})$ includes heart rate, blood pressure, temperature, and $\mathrm{SpO}_2$, while $\mathcal{S}(\textit{bedside measurement})$ includes the vital-sign, rhythm and urine-output concepts.
We define query attention over a set of input tokens $\{y_i\}_{i\in\mathcal{I}}$ as
\begin{equation}
\begin{aligned}
    \operatorname{QAttn}\!\left(w,\{y_i\}_{i\in\mathcal{I}}\right)
    &= \sum_{i\in\mathcal{I}} \pi_i y_i, \\
    \pi_i
    &= \operatorname{softmax}_{i\in\mathcal{I}}
    \left(\frac{y_i^{\top}w}{\sqrt{D}}\right),
\end{aligned}
\end{equation}
where $w\in\mathbb{R}^{D}$ is a learned query vector. Each concept $s$ has a learned concept query $w_s^{\mathrm{con}}$ that attends over its member variable tokens, and each category $g$ has a learned category query $w_g^{\mathrm{cat}}$ that attends over its concept tokens. A learned global query $w^{\mathrm{glob}}$ then attends over the category tokens:
\begin{equation}
\begin{aligned}
    q_{t,s}
    &= \operatorname{QAttn}\!\left(
        w_s^{\mathrm{con}},\{h_{t,j}\}_{j\in\mathcal{V}(s)}
       \right), \\
    r_{t,g}
    &= \operatorname{QAttn}\!\left(
        w_g^{\mathrm{cat}},\{q_{t,s}\}_{s\in\mathcal{S}(g)}
       \right), \\
    o_t
    &= \operatorname{QAttn}\!\left(
        w^{\mathrm{glob}},\{r_{t,g}\}_{g\in\mathcal{G}}
       \right).
\end{aligned}
\end{equation}
This learned aggregation allows the encoder to weight variables and concepts according to their contribution within the predefined clinical hierarchy, rather than treating all members uniformly. Here, $o_t$ denotes the generic output of the hierarchical encoder. For patient observations, such as vital signs, the variable-token construction in Eq. (\ref{eq:obs}) and the corresponding hierarchy produce the patient-state representation $z_t=E_s(x_t)$; when applied to clinical actions, applying the same construction to clinical action variables yields $a_t=E_a(u_t)$. The two encoders share the same design but use independent token encoders and query parameters.

\subsection{Action-Conditioned Latent Predictor}
Given the encoded state and action histories, the transition model $P_\theta$ predicts next latent states using a causal Transformer~\cite{vaswani2017attention} over $[z_d, z_{t-H+1}, \ldots, z_t]$, with the aligned conditioning sequence $[0, a_{t-H+1},\ldots,a_t]$. The static context token $z_d \in \mathbb{R}^D$ combines MLP-encoded continuous covariates and learned categorical embeddings, followed by  normalization and projection; the zero vector indicates that this context token is not action-conditioned. Causal masking ensures each state token can attend only to the static context token and previous or current states.
Rather than appending actions as sequence tokens, as in prior EHR world models~\cite{yang2026clin}, each aligned action embedding modulates its state token within every Transformer block through AdaLN-Zero~\cite{peebles2023scalable}. At layer $\ell$, an action-conditioning network produces shift, scale, and residual-gate parameters for the attention and feed-forward branches:
\begin{equation}
\begin{aligned}
    \relax[&\beta^{\mathrm{attn}}_{t,\ell}, \gamma^{\mathrm{attn}}_{t,\ell}, \alpha^{\mathrm{attn}}_{t,\ell},
      \beta^{\mathrm{ffn}}_{t,\ell}, \gamma^{\mathrm{ffn}}_{t,\ell}, \alpha^{\mathrm{ffn}}_{t,\ell}]
    =
    W_{\mathrm{ada}}^{(\ell)}
    \mathrm{SiLU}(a_t).
\end{aligned}
\end{equation}
Here, $\beta$, $\gamma$, and $\alpha$ denote the shift, scale, and residual-gate parameters, respectively, with the gates initialized near zero. This preserves a causal stream of patient-state tokens while conditioning each transition on its aligned clinical action. After the final layer, the hidden states are projected back to the latent space. Owing to causal masking, a single forward pass produces predictions for all adjacent transitions:
\begin{equation}
    \hat{z}_{k+1}=P_\theta(z_d, z_{1:k}, a_{1:k}),
    \qquad
    k=1,\ldots,H.
\end{equation}

\subsection{Optimization Objective}
HiSAR is trained with a joint-embedding predictive objective. Given the predicted next latent state $\hat{z}_{t+1}$ and the encoded target state $z_{t+1}$, the prediction loss is defined as the mean squared error over patient-time pairs in a minibatch $\mathcal{B}$:
\begin{equation}
    \mathcal{L}_{\mathrm{pred}} = \frac{1}{|\mathcal{B}|D} \sum_{(i,t)\in \mathcal{B}} \left\| \hat{z}^{(i)}_{t+1} - z^{(i)}_{t+1} \right\|_2^2.
\end{equation}
Because decoder-free joint-embedding models can suffer from representational collapse, we apply Sketched Isotropic Gaussian Regularization (SIGReg) to the latent state representations~\cite{balestriero2025lejepa}. SIGReg samples random unit directions, projects the minibatch of latent states onto each direction, and penalizes deviations of the resulting one-dimensional distributions from a standard Gaussian through characteristic-function matching. This encourages an approximately isotropic, non-degenerate latent distribution and thereby discourages representational collapse. The final objective is
\begin{equation}
    \mathcal{L} = \mathcal{L}_{\mathrm{pred}} + \lambda \mathcal{L}_{\mathrm{reg}},
\end{equation}
where $\lambda$ controls the strength of SIGReg regularization. No decoder or raw-EHR reconstruction loss is used; the model learns by predicting next latent patient states.

\section{Experiments}

\subsection{Experimental Setup}
\paragraph{Dataset.}
All experiments use structured ICU trajectories derived from MIMIC-IV v2.2~\cite{johnson2023mimic}. The final cohort contains 72,208 ICU stays from 50,645 unique patients across 65,847 hospital admissions. To prevent patient-level leakage, we split the cohort strictly by patient, yielding 50,599 / 10,676 / 10,933 ICU stays from 35,380 / 7,580 / 7,685 unique patients for training, validation, and testing, respectively. We construct hourly state and action variables from MIMIC-IV raw tables and \texttt{mimic-code}-derived concept tables. The resulting feature set contains 178 variables: 124 observation variables and 54 clinical action variables. These variables are organized into 27 clinical concepts and 6 high-level categories, which define the hierarchy used by HiSAR. ICU trajectories are discretized at 1-hour resolution and capped at $T_{\max}=72$ hours; stays longer than 72 hours are divided into overlapping windows with a stride of 12 hours. Preprocessing yields 279,663 trajectory windows for world-model training and evaluation.

\paragraph{Baselines.}
We compare HiSAR with three complementary encoders.
Clin-JEPA* represents the text-serialization paradigm of recent EHR world models~\cite{adam2026patient,mu2026ehrworld,yang2026clin}, using \texttt{Qwen3-0.6B} to encode natural-language descriptions of hourly states and actions. It is a controlled baseline under our data and evaluation protocol, rather than a checkpoint-equivalent reproduction of the original 8B, multi-phase Clin-JEPA.
\emph{Flat-struct} uses the same schema-aware variable tokens as HiSAR but directly mean-pools them, testing whether a simple structured encoder is sufficient without attention aggregation and hierarchical structure. We further adapt STraTS~\cite{tipirneni2022self} as a flat Transformer-based structured encoder with feature, value, missingness, recency, and count inputs. All structured encoders share the same latent dimension, action-conditioned predictor, objective, data splits, and training protocol.

\paragraph{Implementation details.}
HiSAR uses a 512-dimensional latent space for state and action representations. The action-conditioned predictor is a 4-layer causal Transformer with 8 attention heads and AdaLN-Zero action modulation. We train HiSAR with an MSE latent prediction loss and SIGReg regularization. Models are optimized with AdamW using a learning rate of $1\times10^{-4}$, weight decay $1\times10^{-3}$, batch size 128, BF16 precision, and gradient clipping at 1.0. We train for 10 epochs with a 1\% linear warmup followed by cosine decay to a minimum learning-rate of $1\times10^{-5}$ and choose the best model based on the lowest validation loss. Experiments run on a single NVIDIA H200 GPU and take approximately 0.56 GPU-hours.

\begin{table}[t]
\centering
\small
\caption{\textbf{Transition forecasting in observation space.}
Autoregressively predicted latent states are decoded into the same 124 clinical variables and compared with the observed future values. $R^2=0$ denotes a naive mean predictor; negative values indicate worse performance. HiSAR consistently achieves the highest predictive accuracy across all horizons.}
\label{tab:transition_forecasting_observation}
\begin{tabular}{@{}lrrrr@{}}
\toprule
\textbf{Metric}
& {Clin-JEPA*}
& Flat-struct
& STraTS
& {HiSAR} \\
\midrule
\multicolumn{5}{l}{\textit{One-step prediction}} \\
\quad MSE $\downarrow$
& 1.042 & 0.982 & 0.709
& \textbf{0.631} \\

\quad  $R^2$ $\uparrow$
& -0.043 & 0.018 & 0.290
& \textbf{0.369} \\ \midrule

\multicolumn{5}{l}{\textit{Autoregressive rollout}} \\
\quad  MSE@6h
& 0.983 & 1.043 & 0.674
& \textbf{0.619} \\

\quad  MSE@12h
& 1.017 & 1.137 & 0.700
& \textbf{0.679} \\

\quad  MSE@24h
& 0.876 & 1.154 & 0.635
& \textbf{0.618} \\

\quad  $R^2$@6h
& -0.045 & -0.109 & 0.283
& \textbf{0.341} \\

\quad  $R^2$@12h
& -0.095 & -0.223 & 0.246
& \textbf{0.269} \\

\quad  $R^2$@24h
& -0.095 & -0.443 & 0.206
& \textbf{0.228} \\
\bottomrule
\end{tabular}
\end{table}

\begin{table}[t]
\centering
\small
\caption{\textbf{Latent trajectory geometry.}
Displacement is the within-model Euclidean distance between a patient's admission and final latent states over the 72-hour window. Cohen's $d$ measures separation between stable and deteriorating cohorts; all comparisons have $p<0.001$.}
\label{tab:clinical_latent_geometry}
\begin{tabular}{@{}lrrrr@{}}
\toprule
\textbf{Metric}
& {Clin-JEPA*}
& Flat-struct
& STraTS
& {HiSAR} \\
\midrule
Stable
& 27.76
& 20.81
& 29.65
& 23.98 \\
Deteriorating
& 28.44
& 23.59
& 32.35
& 27.68 \\
Cohen's \(d\) \(\uparrow\)
& 0.220
& 0.640
& 0.534
& \textbf{0.819} \\
Effect size
& Small
& Medium
& Medium
& Large \\
\bottomrule
\end{tabular}
\end{table}

\begin{table*}[bth]
\centering
\caption{\textbf{Downstream multi-task evaluation.}
Frozen representations are evaluated with linear probes and compared with task-supervised baselines. {HiSAR} consistently improves over {Clin-JEPA*} and remains competitive with supervised methods.}
\label{309264435942}
\resizebox{\textwidth}{!}{
\begin{tabular}{ll|cccccccc|r}
\toprule
\textbf{Metric}
& \textbf{Method}
& \textbf{Hosp. mort.}
& \textbf{ICU mort.}
& \textbf{Mort. 7d}
& \textbf{Mort. 14d}
& \textbf{Mort. 30d}
& \textbf{Mort. 90d}
& \textbf{Stay. 7d}
& \textbf{Sepsis ever}
& \textbf{Mean} \\
\midrule
\multirow{4}{*}{AUROC}
& \graycell{{Raw+LR}}
& \graycell{0.825}
& \graycell{0.844}
& \graycell{0.828}
& \graycell{0.819}
& \graycell{0.818}
& \graycell{0.808}
& \graycell{0.745}
& \graycell{0.793}
& \graycell{0.810}
\\

& \graycell{{Raw+LightGBM}}
& \graycell{0.834}
& \graycell{0.852}
& \graycell{0.841}
& \graycell{0.827}
& \graycell{0.822}
& \graycell{0.816}
& \graycell{0.760}
& \graycell{0.812}
& \graycell{0.821}
\\

& {Clin-JEPA*+LR}
& 0.731
& 0.754
& 0.733
& 0.733
& 0.725
& 0.715
& 0.710
& 0.814
& 0.739 \\

& {HiSAR}+LR
& 0.813 & 0.821 & 0.820 & 0.812
& 0.806 & 0.796 & 0.755 & 0.850
& 0.809 \\  \midrule

\multirow{4}{*}{AUPRC}
& \graycell{{Raw+LR}}
& \graycell{0.436}
& \graycell{0.371}
& \graycell{0.292}
& \graycell{0.386}
& \graycell{0.485}
& \graycell{0.570}
& \graycell{0.409}
& \graycell{0.825}
& \graycell{0.472} \\

& \graycell{{Raw+LightGBM}}
& \graycell{0.461}
& \graycell{0.385}
& \graycell{0.320}
& \graycell{0.407}
& \graycell{0.499}
& \graycell{0.587}
& \graycell{0.434}
& \graycell{0.839}
& \graycell{0.491}
\\

& {Clin-JEPA*+LR}
& 0.307
& 0.247
& 0.208
& 0.268
& 0.349
& 0.426
& 0.363
& 0.837
& 0.376 \\

& {HiSAR}+LR
& 0.431 & 0.355 & 0.294 & 0.390
& 0.484 & 0.551 & 0.449 & 0.877
& 0.479 \\
\bottomrule
\end{tabular}
}
\end{table*}

\begin{figure}[!t]
\centering
\includegraphics[width=0.99\linewidth,keepaspectratio]{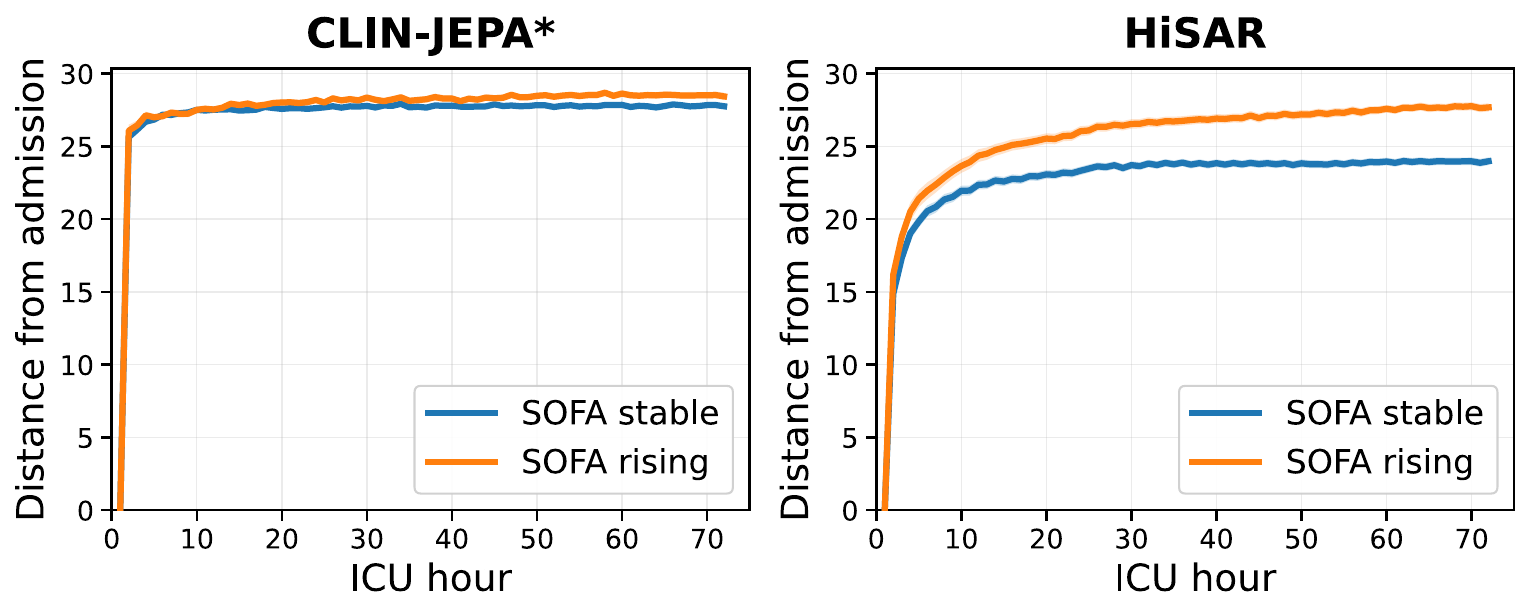}
\caption{
Latent distance from admission over the observed 72-hour ICU window. HiSAR separates SOFA-stable and deteriorating cohorts more strongly than Clin-JEPA* at 72 hours (Cohen's d=0.819 vs 0.220).
}
\label{747129059573}
\end{figure}

\subsection{Results}

\paragraph{Transition forecasting in observation space.}
Because different encoders learn latent spaces with different scales and geometries, prediction errors measured directly in latent space are not comparable across methods. We therefore evaluate whether predicted latent states support accurate forecasting of the same future clinical variables. For each method, we independently train an MLP decoder to map the encoded state at each hour to the corresponding 124 standardized clinical variables. Decoder architecture, training data, and optimization protocol are matched across methods, while the decoder weights are learned separately for each representation. At test time, each frozen decoder is applied to the autoregressively predicted states $\hat{z}_{t+h}$, while the predictor continues to condition on the recorded action sequence. All methods are thus evaluated in the same observation space using MSE and $R^2$, where $R^2=0$ equates to a naive baseline that simply predicts the training set mean for each variable.
Table~\ref{tab:transition_forecasting_observation} shows that structured encoders produce substantially more predictive future states than the text-serialization {Clin-JEPA*} baseline. {Clin-JEPA*} remains below the cohort-mean baseline at all reported horizons ($R^2=-0.043$ at one hour), whereas Flat-struct is only weakly predictive at one hour ($R^2=0.018$) and becomes negative during longer rollouts. Both {STraTS} and {HiSAR} retain positive predictive skill through 24 hours. {HiSAR} achieves the best performance at every reported horizon, improving one-hour $R^2$ from $0.290$ for {STraTS} to $0.369$, and retaining $0.228$ at 24 hours compared with $0.206$ for {STraTS}.

\paragraph{Latent trajectory geometry.}
Accurate transition forecasting does not necessarily imply that movement in the latent space reflects clinically meaningful changes in patient condition. We therefore examine whether patients with worsening organ function move farther from their admission state than clinically stable patients. Because absolute distances depend on the scale and geometry of each model's latent space, we compare stable and deteriorating patients within each model and summarize their separation using the standardized effect size Cohen's $d$.
We define clinical trajectory groups using the Sequential Organ Failure Assessment (SOFA) score~\cite{vincent1996sofa,singer2016third}. Deteriorating stays have an increase of at least three points between mean SOFA in the first and last 12 hours of the 72-hour window. Stable stays have a SOFA standard deviation of at most one and no death within 72 hours, yielding 1,330 stable and 568 deteriorating test stays.
For each stay, we compute the Euclidean distance between its admission and final latent states and assess group separation using Cohen's $d$~\cite{kelley2012effect} and a Mann--Whitney U test.
Figure~\ref{747129059573} shows that the stable and deteriorating trajectories nearly overlap under {Clin-JEPA*}, whereas their distance from admission becomes increasingly separated under {HiSAR}.
As quantified in Table~\ref{tab:clinical_latent_geometry}, {Clin-JEPA*} yields only a small standardized separation ($d=0.220$), compared with $0.640$ for Flat-struct, $0.534$ for {STraTS}, and $0.819$ for {HiSAR} (all $p<0.001$).

\begin{figure}[!t]
\centering
\includegraphics[width=1.0\linewidth,keepaspectratio]{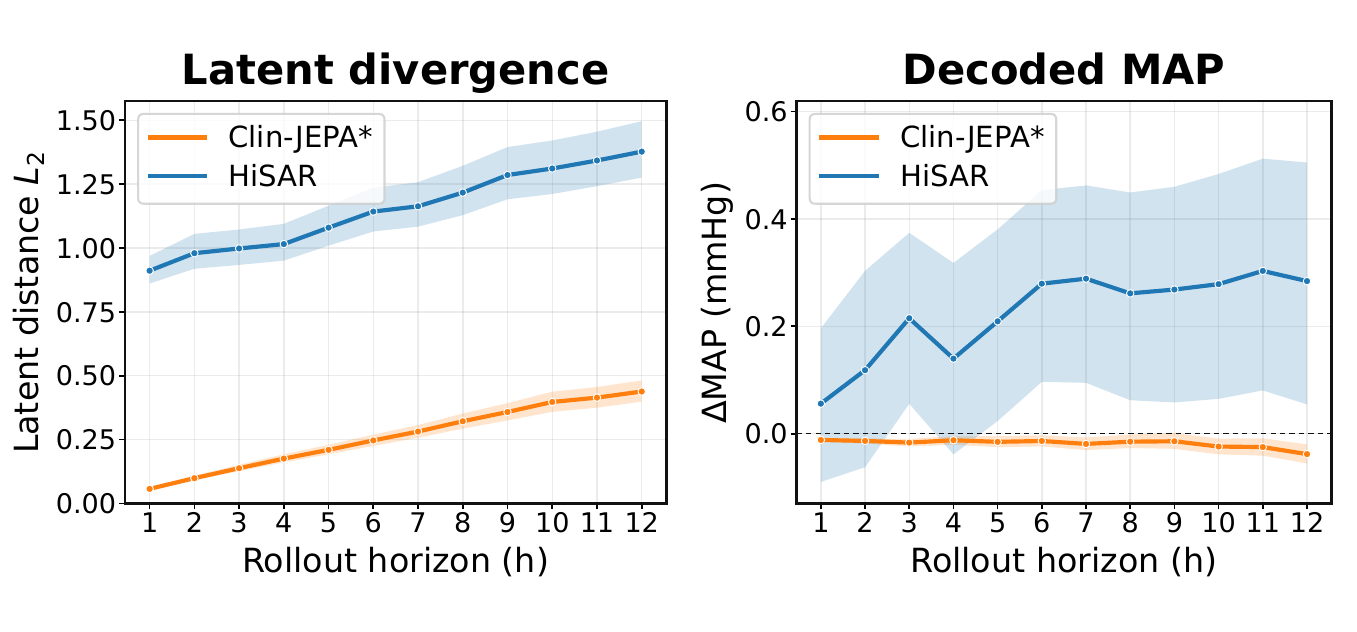}
\caption{\textbf{Action-conditioned treatment sensitivity.} Both models produce diverging rollouts when norepinephrine is removed, but only {HiSAR} yields a positive $\Delta\mathrm{MAP}$ consistent with the expected vasopressor direction.}
\label{fig:action_sensitivity}
\end{figure}

\paragraph{Action-conditioned treatment sensitivity.}
A world model should predict different futures when actions change, rather than relying only on the observed patient history. We study norepinephrine, a commonly used ICU vasopressor, because its intended short-term effect is to raise mean arterial pressure (MAP), providing an interpretable action--response pair~\cite{dellinger2023surviving}.
For 346 held-out onset patients, both {Clin-JEPA*} and {HiSAR} were rolled out from the same 12-hour clinical history under the recorded action sequence and a matched ablation in which only norepinephrine and norepinephrine-equivalent dose (NED) were removed, while all other actions were preserved.
As shown in Figure~\ref{fig:action_sensitivity}, both models produced progressively diverging latent trajectories, showing that their learned dynamics respond to treatment inputs. After decoding the rollouts into clinical variables, {HiSAR} predicted higher MAP under recorded norepinephrine ($+0.28$ mmHg at 12 hours; 95\% CI: $0.05$--$0.51$), whereas {Clin-JEPA*} showed a small opposite-signed separation ($-0.04$ mmHg; 95\% CI: $-0.06$--$-0.02$). Since positive $\Delta\mathrm{MAP}$ follows the expected vasopressor direction, these results show that both models use action information, while {HiSAR} produces a more clinically coherent response.

\paragraph{Downstream multi-task evaluation.}
Beyond transition modeling, we assess whether the learned patient states transfer to task-specific clinical prediction. For {Clin-JEPA*} and {HiSAR}, we freeze the encoder and train a linear logistic-regression probe using only the first 12 ICU hours. We compare against two task-supervised logistic-regression and LightGBM models trained on the corresponding raw features~\cite{ke2017lightgbm}. As shown in Table~\ref{309264435942}, {HiSAR} outperforms {Clin-JEPA*} on all eight tasks, improving mean AUROC/AUPRC from $0.739$/$0.376$ to $0.809$/$0.479$. Despite using a frozen encoder and only a linear probe, {HiSAR} remains competitive with the task-supervised baselines.

\begin{table}[tb]
\small
\centering
\caption{\textbf{Efficiency analysis.} Measurements use BF16 on one NVIDIA H200 GPU. Time-to-best denotes GPU-hours to the lowest-validation-loss checkpoint.}
\label{tab:efficiency}
\begin{tabular}{lrr}
\toprule
\textbf{Metric} & \textbf{{Clin-JEPA*}} & \textbf{{HiSAR}} \\
\midrule
\multicolumn{3}{l}{\textit{Model size}} \\
\quad Encoder params         & 601.2M & 5.8M \\
\quad Total params           & 619.1M & 30.0M \\
\quad Trainable params                   & 23.1M  & 30.0M \\
\midrule
\multicolumn{3}{l}{\textit{Encoder cost}} \\
\quad Throughput (enc/s) $\uparrow$ & 561 & \textbf{134{,}389} \\
\quad Inference memory (GB) $\downarrow$    & 3.53 & \textbf{0.80} \\
\midrule
\multicolumn{3}{l}{\textit{Training cost}} \\
\quad Peak memory (GB) $\downarrow$ & 32.43 & \textbf{4.9} \\
\quad Max batch / step $\uparrow$       & 2    & \textbf{128} \\
\quad Time-to-best (GPU-hours) $\downarrow$  & $\sim$21 & \textbf{$\sim$0.56} \\
\bottomrule
\end{tabular}
\end{table}

\paragraph{Efficiency analysis.}
{HiSAR} avoids repeatedly processing serialized EHR text with a general-purpose LM. Table~\ref{tab:efficiency} compares {Clin-JEPA*} and {HiSAR} under their native training recipes: the former updates only LoRA adapters and prediction heads, whereas the latter trains all parameters end-to-end. Their trainable parameter counts are similar (23.1M versus 30.0M) but {Clin-JEPA*} must execute its full 601.2M-parameter encoder. On a single H200 GPU, {HiSAR} achieves approximately $240\times$ higher encoder throughput (134,389 versus 561 states/s) and lower inference memory (0.80 versus 3.53\,GB). During training, it supports batch size 128 with 4.9\,GB peak memory and reaches its best checkpoint in 0.56 GPU-hours, compared with batch size 2, 32.43\,GB, and approximately 21 GPU-hours for {Clin-JEPA*}.

\begin{table}[tb]
\centering
\small
\caption{\textbf{Ablation study of HiSAR components.}
\(S\), \(O\), and \(H\) denote schema semantics, observation context, and hierarchical aggregation; clinical content $C$ defines the patient state and is therefore retained in all variants.}
\label{tab:ablation_study}
\begin{tabular}{lrrr}
\toprule
Variant
& Obs. $R^2$@1h
& Cohen's \(d\)
& AUROC  \\
\midrule
HiSAR w/o \(S,O\)
& 0.300
& 0.556
& 0.802 \\

HiSAR w/o \(S\)
& 0.284
& 0.645
& 0.807 \\

HiSAR w/o \(O\)
& 0.197
& 0.688
& 0.810 \\

HiSAR w/o \(H\)
& 0.337
& 0.632
& \textbf{0.822} \\

HiSAR (full)
& \textbf{0.369}
& \textbf{0.819}
& 0.809 \\
\bottomrule
\end{tabular}
\end{table}
\paragraph{Ablation study on model design.}
Table~\ref{tab:ablation_study} evaluates matched deletions from full HiSAR. Removing \(S\), \(O\), or \(H\) lowers observation-space \(R^2\)@1h from \(0.369\) to \(0.284\), \(0.197\), and \(0.337\), respectively; removing both \(S\) and \(O\) yields \(0.300\). Restoring either \(S\) or \(O\) to this joint ablation improves Cohen's \(d\) and AUROC, while restoring both produces the strongest \(R^2\) and \(d\), demonstrating their complementary roles. The w/o-\(H\) variant retains all \(C+S+O\) tokens but uses flat attention. Restoring the hierarchy raises \(R^2\) from \(0.337\) to \(0.369\) and \(d\) from \(0.632\) to \(0.819\), whereas the flat variant attains the highest AUROC (\(0.822\)). Since transition forecasting and clinically aligned latent dynamics are central to world modeling, these gains are more consequential than the modest difference in classification performance.

\begin{figure}[!t]
\centering
\includegraphics[width=1.0\linewidth,keepaspectratio]{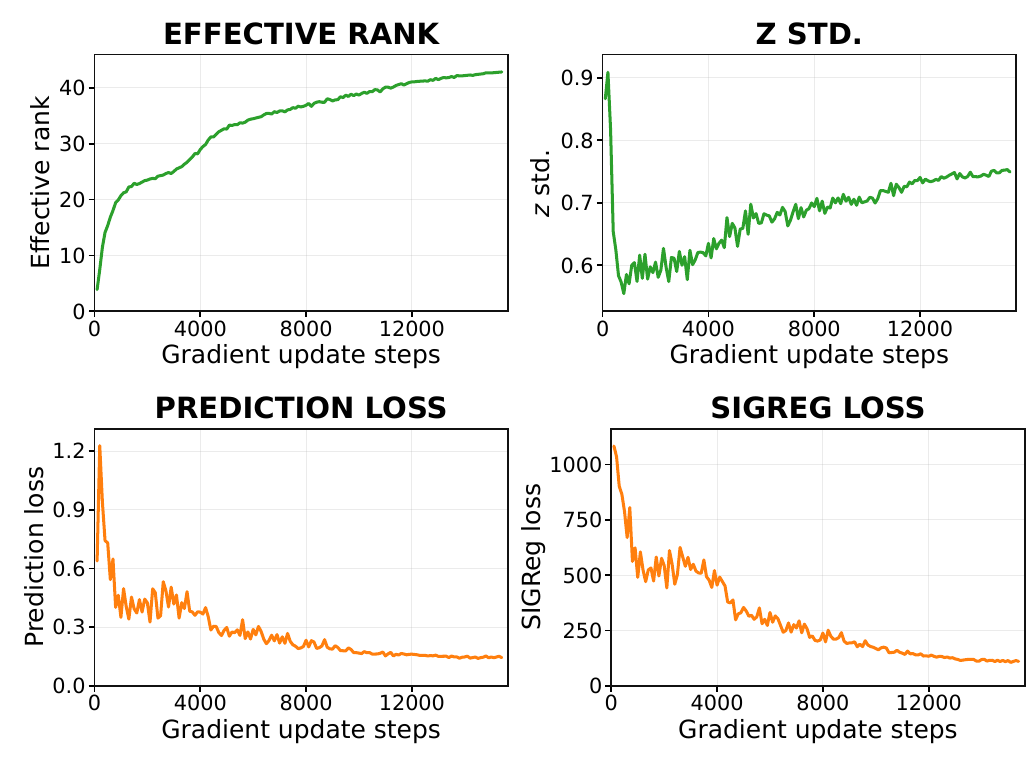}
\caption{Training stability and collapse diagnostics.
}
\label{fig_training_stability}
\end{figure}

\paragraph{Training stability.}
Figure~\ref{fig_training_stability} shows that HiSAR trains stably under a single-phase decoder-free objective. Prediction and SIGReg losses decrease, while effective rank increases and latent standard deviation remains non-zero, suggesting that the learned patient-state representations do not collapse.

\begin{figure}[!t]
\centering
\includegraphics[width=1.0\linewidth,keepaspectratio]{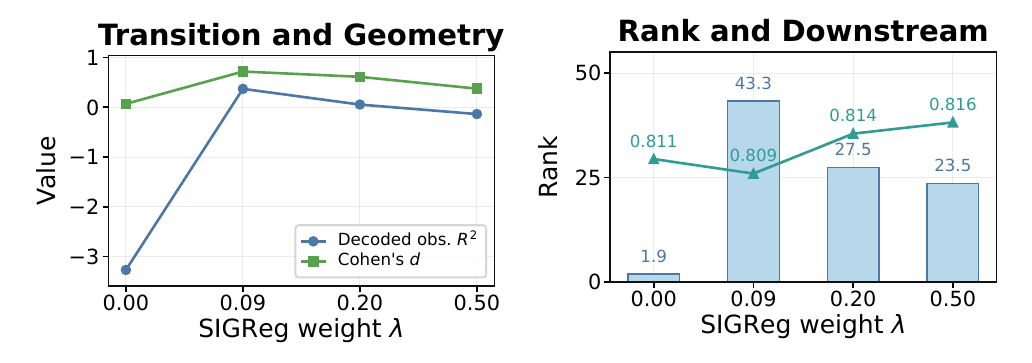}
\caption{Effect of SIGReg weight.
}
\label{fig_sigreg_lambda}
\end{figure}

\paragraph{Effects of SIGReg weight.}
Figure~\ref{fig_sigreg_lambda} studies the effect of the SIGReg weight \(\lambda\). We set \(\lambda=0.09\) a priori following the released LeWM implementation~\cite{maes2026leworldmodel}. Without SIGReg, the representation collapses, with effective rank near 1 and negative transition \(R^2\). Moderate regularization prevents collapse, but overly strong regularization reduces rank and weakens trajectory separation.

\section{Conclusion}
We introduced HiSAR, a hierarchical state-action framework for efficient EHR world modeling. By directly encoding native clinical variables and their hierarchical structure, HiSAR bypasses the text-serialization bottleneck to learn patient dynamics. It achieves stronger observation-space forecasting and SOFA-aligned trajectory separation than text-based and flat-structured baselines. Furthermore, its downstream utility is comparable to fully supervised alternatives while substantially reducing computational cost. Retrospective ablation of norepinephrine shows that HiSAR's simulated rollouts align with expected treatment effects. Nevertheless, our current study is limited to a single ICU cohort and retrospective action-ablation analysis rather than formal causal treatment-effect estimation. Future work will extend HiSAR to broader clinical datasets, develop richer action representations, and explore the integration of structural causal models to enable causally grounded treatment-conditioned reasoning.

\bibliography{aaai2027}

\onecolumn
\appendix
\renewcommand{\thefigure}{S\arabic{figure}}
\setcounter{figure}{0}
\renewcommand{\thetable}{S\arabic{table}}
\setcounter{table}{0}
\newcommand{\scoreci}[3]{#1 {\scriptsize[#2,#3]}}

\section{Dataset and structured feature set}
\label{846153877598}
We use MIMIC-IV v2.2 ICU data to construct hourly structured patient
trajectories~\cite{johnson2023mimic}. We include adult ICU stays with admission age at least 18 years and ICU length
of stay of at least 6 hours. Stays are represented at 1-hour resolution and are
capped at a maximum trajectory length of 72 hours. ICU stays longer than 72
hours are divided into overlapping windows with a stride of 12 hours. The final
processed cohort contains 72,208 ICU stays from 50,645 unique patients. The
patient-level train/validation/test split contains 50,599/10,676/10,933 ICU
stays, respectively. For HiSAR pretraining with history length $H$=12, windows
must contain at least $H$+1=13 hours, resulting in 197,027 training windows.
For downstream evaluation, we require an admission-anchored 12-hour
context window and a 24-hour prediction horizon, retaining
31,138/6,531/6,779 train/validation/test stays.
Table~\ref{525720244200} summarizes the cohort construction and split statistics. Tables~\ref{390784300480}
and~\ref{790678921041} list the structured observation and action feature sets used by the
HiSAR state and action encoders, respectively.

\begin{table*}[ht]
\centering
\small
\caption{
\textbf{Cohort construction and split statistics.} ICU stays are split at the patient
level to prevent patient-level leakage. HiSAR pretraining uses hourly windows
with history length \(H=12\), while downstream evaluation uses an
admission-anchored 12-hour context and 24-hour horizon.
}
\label{525720244200}
\begin{tabular}{l r r r r}
\toprule
\textbf{Quantity} & \textbf{Total} & \textbf{Train} & \textbf{Val.} & \textbf{Test} \\
\midrule
Patients & 50,645 & 35,380 & 7,580 & 7,685 \\
ICU stays & 72,208 & 50,599 & 10,676 & 10,933 \\
All trajectory windows & 282,260 & 198,887 & 40,527 & 42,846 \\
HiSAR \(H=12\) eligible windows & 279,663 & 197,027 & 40,164 & 42,472 \\
Downstream anchored stays & 44,448 & 31,138 & 6,531 & 6,779 \\
\bottomrule
\end{tabular}
\end{table*}

\begin{table*}[ht]
\centering
\small
\caption{\textbf{State observation feature set used by the HiSAR state encoder.} Variables
are reported using raw pipeline column names and are grouped by clinical concept
and high-level category, which define the hierarchy used by the structured
encoder. Source tables refer to processed MIMIC-Code-derived concept tables in
the \texttt{mimiciv\_derived.*} namespace.}
\label{390784300480}
\begin{tabular}{p{0.12\textwidth} p{0.18\textwidth} p{0.44\textwidth} p{0.16\textwidth}}
\toprule
\textbf{Concept} & \textbf{Category} & \textbf{Variables} & \textbf{Source table} \\
\midrule
{bg} & {lab\_measurement} & {so2}, {po2}, {pco2}, {fio2}, {fio2\_chartevents}, {ph}, {baseexcess}, {bicarbonate}, {totalco2}, {hematocrit}, {hemoglobin}, {chloride}, {calcium}, {potassium}, {sodium}, {lactate}, {glucose}, {aado2}, {aado2\_calc}, {pao2fio2ratio} & {mimiciv\_derived.bg} \\
{blood\_differential} & {lab\_measurement} & {wbc}, {neutrophils\_abs}, {lymphocytes\_abs}, {monocytes\_abs}, {eosinophils\_abs}, {basophils\_abs}, {bands}, {immature\_granulocytes}, {nrbc} & {mimiciv\_derived.blood\_differential} \\
{cardiac\_marker} & {lab\_measurement} & {ck\_mb}, {ntprobnp}, {troponin\_t} & {mimiciv\_derived.cardiac\_marker} \\
{chemistry} & {lab\_measurement} & {albumin}, {globulin}, {total\_protein}, {aniongap}, {bicarbonate}, {bun}, {calcium}, {chloride}, {creatinine}, {glucose}, {sodium}, {potassium} & {mimiciv\_derived.chemistry} \\
{coagulation} & {lab\_measurement} & {d\_dimer}, {fibrinogen}, {thrombin}, {inr}, {pt}, {ptt} & {mimiciv\_derived.coagulation} \\
{complete\_blood\_count} & {lab\_measurement} & {hematocrit}, {hemoglobin}, {mch}, {mchc}, {mcv}, {platelet}, {rbc}, {rdw}, {rdwsd}, {wbc} & {mimiciv\_derived.complete\_blood\_count} \\
{enzyme} & {lab\_measurement} & {alt}, {alp}, {ast}, {amylase}, {bilirubin\_total}, {bilirubin\_direct}, {bilirubin\_indirect}, {ck\_cpk}, {ck\_mb}, {ggt}, {ld\_ldh} & {mimiciv\_derived.enzyme} \\
{gcs} & {score} & {gcs}, {gcs\_motor}, {gcs\_verbal}, {gcs\_eyes}, {gcs\_unable} & {mimiciv\_derived.gcs} \\
{height} & {bedside\_measurement} & {height} & {mimiciv\_derived.height} \\
{inflammation} & {lab\_measurement} & {crp} & {mimiciv\_derived.inflammation} \\
{kdigo\_stages} & {organfailure} & {creat}, {creat\_low\_past\_7day}, {creat\_low\_past\_48hr}, {aki\_stage\_creat}, {uo\_rt\_6hr}, {uo\_rt\_12hr}, {uo\_rt\_24hr}, {aki\_stage\_uo}, {aki\_stage\_crrt}, {aki\_stage}, {aki\_stage\_smoothed} & {mimiciv\_derived.kdigo\_stages} \\
{oxygen\_delivery} & {bedside\_measurement} & {o2\_flow}, {o2\_flow\_additional}, {o2\_delivery\_device\_1} & {mimiciv\_derived.oxygen\_delivery} \\
{rhythm} & {bedside\_measurement} & {heart\_rhythm}, {ectopy\_type}, {ectopy\_frequency} & {mimiciv\_derived.rhythm} \\
{sofa} & {score} & {sofa\_24hours}, {respiration\_24hours}, {coagulation\_24hours}, {liver\_24hours}, {cardiovascular\_24hours}, {cns\_24hours}, {renal\_24hours} & {mimiciv\_derived.sofa} \\
{urine\_output} & {bedside\_measurement} & {urineoutput} & {mimiciv\_derived.urine\_output} \\
{urine\_output\_rate} & {bedside\_measurement} & {uo}, {urineoutput\_6hr}, {urineoutput\_12hr}, {urineoutput\_24hr}, {uo\_mlkghr\_6hr}, {uo\_mlkghr\_12hr}, {uo\_mlkghr\_24hr}, {weight} & {mimiciv\_derived.urine\_output\_rate} \\
{vitalsign} & {bedside\_measurement} & {heart\_rate}, {sbp}, {dbp}, {mbp}, {sbp\_ni}, {dbp\_ni}, {mbp\_ni}, {resp\_rate}, {temperature}, {spo2}, {glucose} & {mimiciv\_derived.vitalsign} \\
{weight\_durations} & {bedside\_measurement} & {weight}, {weight\_type} & {mimiciv\_derived.weight\_durations} \\
\bottomrule
\end{tabular}
\end{table*}

\begin{table*}[t]
\centering
\small
\caption{\textbf{Clinical action feature set used by the HiSAR action encoder.} Variables include medications, ventilatory support, renal replacement
therapy, invasive procedures, and treatment settings aggregated at hourly
resolution. Variables are grouped by clinical concept and high-level category;
source tables refer to processed MIMIC-Code-derived tables in the
\texttt{mimiciv\_derived.*} namespace.}
\label{790678921041}
\begin{tabular}{p{0.12\textwidth} p{0.18\textwidth} p{0.44\textwidth} p{0.16\textwidth}}
\toprule
\textbf{Concept} & \textbf{Category} & \textbf{Variables} & \textbf{Source table} \\
\midrule
{antibiotic} & {medication\_action} & {antibiotic}, {route} & {mimiciv\_derived.antibiotic} \\
crrt & treatment\_action & crrt\_mode, {access\_pressure}, {blood\_flow}, {citrate}, {current\_goal}, {dialysate\_fluid}, {dialysate\_rate}, {effluent\_pressure}, {filter\_pressure}, {heparin\_concentration}, {heparin\_dose}, {hourly\_patient\_fluid\_removal}, {prefilter\_replacement\_rate}, {postfilter\_replacement\_rate}, {replacement\_fluid}, {replacement\_rate}, {return\_pressure}, {ultrafiltrate\_output}, {system\_active}, {clots}, {clots\_increasing}, {clotted} & {mimiciv\_derived.crrt} \\
{invasive\_line} & {treatment\_action} & {line\_type}, {line\_site} & {mimiciv\_derived.invasive\_line} \\
{neuroblock} & {medication\_action} & {drug\_rate}, {drug\_amount} & {mimiciv\_derived.neuroblock} \\
{norepinephrine\_equivalent\_dose} & {medication\_action} & {norepinephrine\_equivalent\_dose} & {mimiciv\_derived.norepinephrine\_equivalent\_dose} \\
{rrt} & {treatment\_action} & {dialysis\_present}, {dialysis\_active}, {dialysis\_type} & {mimiciv\_derived.rrt} \\
{vasoactive\_agent} & {medication\_action} & {dopamine}, {epinephrine}, {norepinephrine}, {phenylephrine}, {vasopressin}, {dobutamine}, {milrinone} & {mimiciv\_derived.vasoactive\_agent} \\
{ventilation} & {treatment\_action} & {ventilation\_status} & {mimiciv\_derived.ventilation} \\
{ventilator\_setting} & {treatment\_action} & {respiratory\_rate\_set}, {respiratory\_rate\_total}, {respiratory\_rate\_spontaneous}, {minute\_volume}, {tidal\_volume\_set}, {tidal\_volume\_observed}, {tidal\_volume\_spontaneous}, {plateau\_pressure}, {peep}, {fio2}, {flow\_rate}, {ventilator\_mode}, {ventilator\_mode\_hamilton}, {ventilator\_type} & {mimiciv\_derived.ventilator\_setting} \\
\bottomrule
\end{tabular}
\end{table*}

\section{Further implementation details}
\label{174352316419}

Table~\ref{tab:baseline_differences} summarizes differences in implementing {Clin-JEPA*}. Table~\ref{627866758055} details the complete architectural configuration and learnable parameter breakdown for the structured HiSAR model used in our main experiments.

\begin{table*}[ht]
\centering
\caption{\textbf{Methodological controls for the text-based baseline.} 
{Clin-JEPA*} provides a controlled reduced-scale proxy for the LM-serialization paradigm. It shares HiSAR’s cohort, splits, latent dimension, training objective, and evaluation protocol, while retaining the text encoder and interleaved predictor characteristic of Clin-JEPA.}
\label{tab:baseline_differences}
\begin{tabular}{lcc}
\toprule
\textbf{Component} & \textbf{Published Clin-JEPA~\cite{yang2026clin}} & \textbf{Controlled Proxy: {Clin-JEPA*}} \\
\midrule
Input serialization 
& Demographics/states/actions $\rightarrow$ text 
& Identical \\

LM backbone 
& Qwen3-8B (\(D=4096\)) 
& Qwen3-0.6B (\(D=512\)) \\

Encoder adaptation 
& Frozen backbone with trainable LoRA adapters 
& Identical \\

LoRA configuration 
& Rank 16, \(\alpha=32\)
& Identical\\

Embedding extraction 
& Last-token hidden state 
& Last-token hidden state with linear projection \\

Predictor design 
& Block-causal interleaved Transformer 
& Identical \\

Predictor scale 
& 6 layers, 8 heads, \(D=1024\) 
& 4 layers, 8 heads, \(D=512\) \\ \midrule

Training curriculum 
& Multi-phase co-training
& Single-phase (matched to HiSAR) \\

Training objective 
& JEPA multi-step prediction
& Next-latent-state+SIGReg (matched to HiSAR) \\ \midrule

Cohort/splits 
& Original MIMIC-IV splits
& Matched to HiSAR \\

Evaluation protocol 
& Original protocols
& Matched to HiSAR \\

\bottomrule
\end{tabular}
\end{table*}

\begin{table*}[ht]
\centering
\caption{
\textbf{Architecture and parameter breakdown of {HiSAR}.}
The table reports the architecture settings and learnable parameter counts for
the structured {HiSAR} model used in the main experiments. All
29.97M parameters are trained end-to-end.
}
\label{627866758055}
\small
\begin{tabular}{llr}
\toprule
\textbf{Component / Hyperparameter} & \textbf{Value} & \textbf{Params} \\
\midrule
Structured variables
& 178 total: 124 state, 54 action
& -- \\

Clinical hierarchy
& 27 concepts, 6 categories
& -- \\

History length
& \(H=12\)
& -- \\

Latent dimension
& \(D=512\)
& -- \\

Variable-token dimension
& 512
& -- \\

Hierarchy pooling
& learned concept/category query attention; global category-query attention
& -- \\

Predictor max positions
& 73
& -- \\

AdaLN Transformer depth
& 4 blocks
& -- \\

Attention heads
& 8
& -- \\

Predictor FFN dimension
& 2,048
& -- \\

Projection-head hidden dimension
& 2,048
& -- \\

\midrule
\multicolumn{3}{l}{\textbf{Parameter breakdown}} \\
\midrule

State {HiSAR} encoder
& 124 variables; 18 concept and 4 category attention queries
& 2,770,944 \\

Action {HiSAR} encoder
& 54 variables; 9 concept and 2 category attention queries
& 2,765,312 \\

Demographic encoder
& age/first-ICU MLP + gender/race embeddings
& 232,192 \\

AdaLN input/output projections
& state/action/demo projections, positional embedding, final norm/projection
& 1,089,024 \\

AdaLN Transformer blocks \(4\times\)
& self-attention + FFN + action modulation \(512\rightarrow 6D\)
& 18,905,088 \\

State projection head
& \(512 \rightarrow 2048 \rightarrow 512\) with BatchNorm
& 2,103,808 \\

Prediction projection head
& \(512 \rightarrow 2048 \rightarrow 512\) with BatchNorm
& 2,103,808 \\

SIGReg regularizer
& 17 knots; random projections sampled at runtime
& 0 \\

\midrule
\textbf{Total}
& --
& \textbf{29,970,176} \\
\bottomrule
\end{tabular}
\end{table*}

\section{Downstream evaluation protocols and task definitions}
\label{371953287538}

\paragraph{Downstream cohort and task labels.}
We evaluate stay-level prediction tasks on an ICU-admission-anchored cohort.
For each ICU stay, the observed context consists of the first \(C=12\) ICU hours. We further require each stay to have at least 36 observed ICU hours (the 12-hour context plus a 24-hour rollout horizon). This criterion only defines the cohort: the HiSAR and Clin-JEPA* representations and the raw-feature baselines use only the first 12 ICU hours. The resulting downstream cohort contains 44,448 ICU stays: 31,138 training, 6,531 validation, and 6,779 test stays.

All downstream labels are constructed at the ICU-stay level. Mortality labels
use MIMIC-IV hospital admission death time when available. For post-discharge
mortality horizons, patient-level date of death is used as a fallback and is
compared at date resolution from ICU admission. ICU mortality is defined by
death during the ICU interval. Sepsis is derived from the MIMIC-IV derived
\texttt{sepsis3} concept table. Table~\ref{tab:downstream_task_definitions} shows the details.

\begin{table*}[ht]
\centering
\caption{\textbf{Downstream task definitions and label prevalence.}
Counts are reported as positive cases over all eligible ICU stays in each split.}
\label{tab:downstream_task_definitions}
\resizebox{\textwidth}{!}{
\begin{tabular}{llrrrr}
\toprule
\textbf{Task} & \textbf{Positive label definition}
& \textbf{Train} & \textbf{Val} & \textbf{Test} & \textbf{Total} \\
\midrule
Hospital mortality
& Hospital discharge death flag
& 3,936/31,138 & 869/6,531 & 899/6,779 & 5,704/44,448 \\
ICU mortality
& Death between ICU admission and ICU discharge
& 2,537/31,138 & 561/6,531 & 556/6,779 & 3,654/44,448 \\
7-day mortality
& Death within 7 days of ICU admission
& 2,220/31,138 & 498/6,531 & 468/6,779 & 3,186/44,448 \\
14-day mortality
& Death within 14 days of ICU admission
& 3,597/31,138 & 805/6,531 & 777/6,779 & 5,179/44,448 \\
30-day mortality
& Death within 30 days of ICU admission
& 5,099/31,138 & 1,128/6,531 & 1,133/6,779 & 7,360/44,448 \\
90-day mortality
& Death within 90 days of ICU admission
& 7,063/31,138 & 1,606/6,531 & 1,572/6,779 & 10,241/44,448 \\
Prolonged ICU stay
& ICU length of stay \(>7\) days
& 5,679/31,138 & 1,159/6,531 & 1,226/6,779 & 8,064/44,448 \\
Sepsis ever
& Any \texttt{mimiciv\_derived.sepsis3=true} during ICU stay
& 17,488/31,138 & 3,669/6,531 & 3,795/6,779 & 24,952/44,448 \\
\bottomrule
\end{tabular}}
\end{table*}

\paragraph{HiSAR and Clin-JEPA* inputs.}
HiSAR consumes structured hourly EHR variables through its hierarchical
state-action encoder. Observation and action variables are encoded separately
and aggregated into latent state and action representations. Clin-JEPA* denotes
our controlled text-based baseline: hourly state/action information is rendered
as text and encoded by a Qwen3-0.6B-based text encoder. Both models are
evaluated through the same frozen-representation interface and the same
train/validation/test splits. For both methods, we freeze the pretrained encoder and train
a separate L2-regularized logistic regression probe for each task. The representation concatenates the
mean state latent over the first 12 hours, the mean action latent over the first
12 hours, and the static/demographic embedding. For HiSAR and Clin-JEPA* this
gives a 1,536-dimensional vector. 

\paragraph{Task-supervised raw baselines.}
We include two task-supervised raw-feature baselines. These models are trained
directly on first-12-hour structured EHR features and therefore serve as
supervised raw-feature comparators rather than representation-learning methods.
{Raw+LR} uses L2-regularized logistic regression on Clin-JEPA-style
summary features: for each of 178 dynamic variables, we compute
\(\{\mathrm{mean}, \mathrm{last}, \mathrm{min}, \mathrm{max}, \mathrm{std},
\Delta\}\) over the first 12 hours and append six static covariates, producing
1,074 features. {Raw+LightGBM} uses flattened first-12-hour raw value
channels for the same 178 variables plus the same six static covariates,
producing 2,142 features. It excludes explicit missingness, count, and recency
channels.

\begin{table*}[ht]
  \small
  \centering
    \caption{Downstream prediction across eight stay-level outcomes: AUROC and AUPRC with 95\% confidence intervals.}
  \label{172680906407}
  \begin{tabular}{llcccc}
  \toprule
  \textbf{Metric}
  & \textbf{Task}
  & \textbf{{Raw+LR}}
  & \textbf{{Raw+LightGBM}}
  & \textbf{{Clin-JEPA*+LR}}
  & \textbf{{HiSAR}+LR} \\
  \midrule

  \multirow{9}{*}{AUROC}
  & Hosp. mort.
  & \scoreci{0.825}{0.810}{0.837}
  & \scoreci{0.834}{0.820}{0.846}
  & \scoreci{0.731}{0.712}{0.747}
  & \scoreci{0.813}{0.799}{0.828} \\

  & ICU mort.
  & \scoreci{0.844}{0.826}{0.861}
  & \scoreci{0.852}{0.836}{0.867}
  & \scoreci{0.754}{0.733}{0.774}
  & \scoreci{0.821}{0.802}{0.838} \\

  & Mort. 7d
  & \scoreci{0.828}{0.809}{0.847}
  & \scoreci{0.841}{0.822}{0.858}
  & \scoreci{0.733}{0.710}{0.756}
  & \scoreci{0.820}{0.801}{0.838} \\

  & Mort. 14d
  & \scoreci{0.819}{0.803}{0.833}
  & \scoreci{0.827}{0.812}{0.841}
  & \scoreci{0.733}{0.715}{0.750}
  & \scoreci{0.812}{0.796}{0.825} \\

  & Mort. 30d
  & \scoreci{0.818}{0.805}{0.831}
  & \scoreci{0.822}{0.808}{0.834}
  & \scoreci{0.725}{0.709}{0.740}
  & \scoreci{0.806}{0.791}{0.818} \\

  & Mort. 90d
  & \scoreci{0.808}{0.797}{0.821}
  & \scoreci{0.816}{0.805}{0.828}
  & \scoreci{0.715}{0.702}{0.728}
  & \scoreci{0.796}{0.783}{0.809} \\

  & Stay. 7d
  & \scoreci{0.745}{0.730}{0.759}
  & \scoreci{0.760}{0.745}{0.774}
  & \scoreci{0.710}{0.695}{0.727}
  & \scoreci{0.755}{0.740}{0.769} \\

  & Sepsis ever
  & \scoreci{0.793}{0.783}{0.804}
  & \scoreci{0.812}{0.802}{0.822}
  & \scoreci{0.814}{0.804}{0.824}
  & \scoreci{0.850}{0.841}{0.859} \\

  \cline{2-6}
  & Mean
  & \scoreci{0.810}{0.795}{0.824}
  & \scoreci{0.821}{0.806}{0.834}
  & \scoreci{0.739}{0.723}{0.756}
  & \scoreci{0.809}{0.794}{0.823} \\

  \midrule

  \multirow{9}{*}{AUPRC}
  & Hosp. mort.
  & \scoreci{0.436}{0.402}{0.474}
  & \scoreci{0.461}{0.426}{0.496}
  & \scoreci{0.307}{0.278}{0.336}
  & \scoreci{0.431}{0.396}{0.465} \\

  & ICU mort.
  & \scoreci{0.371}{0.328}{0.416}
  & \scoreci{0.385}{0.344}{0.430}
  & \scoreci{0.247}{0.214}{0.282}
  & \scoreci{0.355}{0.311}{0.393} \\

  & Mort. 7d
  & \scoreci{0.292}{0.256}{0.334}
  & \scoreci{0.320}{0.278}{0.364}
  & \scoreci{0.208}{0.175}{0.245}
  & \scoreci{0.294}{0.256}{0.334} \\

  & Mort. 14d
  & \scoreci{0.386}{0.350}{0.421}
  & \scoreci{0.407}{0.371}{0.445}
  & \scoreci{0.268}{0.241}{0.297}
  & \scoreci{0.390}{0.355}{0.423} \\

  & Mort. 30d
  & \scoreci{0.485}{0.455}{0.516}
  & \scoreci{0.499}{0.466}{0.531}
  & \scoreci{0.349}{0.322}{0.377}
  & \scoreci{0.484}{0.452}{0.514} \\

  & Mort. 90d
  & \scoreci{0.570}{0.544}{0.597}
  & \scoreci{0.587}{0.561}{0.614}
  & \scoreci{0.426}{0.403}{0.451}
  & \scoreci{0.551}{0.524}{0.576} \\

  & Stay. 7d
  & \scoreci{0.409}{0.380}{0.437}
  & \scoreci{0.434}{0.404}{0.462}
  & \scoreci{0.363}{0.337}{0.388}
  & \scoreci{0.449}{0.422}{0.479} \\

  & Sepsis ever
  & \scoreci{0.825}{0.812}{0.837}
  & \scoreci{0.839}{0.827}{0.851}
  & \scoreci{0.837}{0.824}{0.849}
  & \scoreci{0.877}{0.867}{0.887} \\

  \cline{2-6}
  & Mean
  & \scoreci{0.472}{0.441}{0.504}
  & \scoreci{0.491}{0.460}{0.524}
  & \scoreci{0.376}{0.349}{0.403}
  & \scoreci{0.479}{0.448}{0.509} \\

  \bottomrule
  \end{tabular}
\end{table*}

\end{document}